\documentclass[letterpaper]{article}
\usepackage{aaai2027}
\usepackage[hyphens]{url}
\usepackage{graphicx}
\usepackage{natbib}
\usepackage{caption}
\usepackage{algorithm}
\usepackage{algorithmic}

\usepackage{newfloat}
\usepackage{listings}
\DeclareCaptionStyle{ruled}{labelfont=normalfont,labelsep=colon,strut=off} 
\floatstyle{ruled}
\newfloat{listing}{tb}{lst}{}
\floatname{listing}{Listing}

\usepackage{booktabs}
\usepackage{amsmath}
\usepackage{amssymb}
\usepackage{multirow}

\title{Anticipating Physical Consequences: Skill-Conditioned World Tokens for Robotic Manipulation}
\author {
    Shuyang Hao,
    Shuaijun Liu,
    Chenglong Zhang,
    Feiyang You,
    Ningxin Su\corresponding
}
\affiliations {
    The Hong Kong University of Science and Technology (Guangzhou)\\
}

\begin{document}
\maketitle

\begin{abstract}
Vision-Language-Action (VLA) models excel in robotic manipulation but often lack the explicit 3D physical foresight required for complex interactions. While integrating world models enables the anticipation of future states, unconditionally forecasting the entire global scene inherently dilutes a model's representational capacity, yielding imprecise spatial priors. In reality, physical interactions are strictly skill-dependent: the spatial geometric focus required to pick up an object differs drastically from the planar dynamics needed to push it. To address this, we propose Anticipating Physical Consequences (APC), a foresight-augmented VLA framework utilizing skill-conditioned world tokens. APC explicitly decouples macro-level intent from micro-level continuous control via a latent world bottleneck. By conditioning future predictions on the anticipated macro-skill, APC concentrates its representational capacity entirely on skill-induced physical transitions, effectively filtering out task-irrelevant global contexts. To guarantee genuine 3D grounding, this latent bottleneck is rigorously regularized during training via multi-step kinematic tracking and localized geometry rendering using a residual dynamic Gaussian head. Conditioned on these highly focused, task-centric spatial priors, APC achieves substantially more robust and geometrically precise continuous control. Extensive experiments demonstrate that APC significantly outperforms reactive VLA baselines, establishing a highly effective paradigm for 3D spatial reasoning in robotics.
\end{abstract}

\section{Introduction}

The convergence of large-scale vision-language pretraining and embodied AI has established Vision-Language-Action (VLA) models~\cite{brohan2023rt1roboticstransformerrealworld,pmlr-v229-zitkovich23a,li2024cogactfoundationalvisionlanguageactionmodel,zheng2025universal,xiao2026avavlaimprovingvisionlanguageactionmodels} as a dominant paradigm for robotic manipulation. By mapping multi-modal observations and natural language instructions directly to low-level continuous actions, these models exhibit strong generalization across diverse environments~\cite{11448986,zhang2026atomicvlaunlockingpotentialatomic,zeng2024adamoetokenadaptiveroutingnull,li2025spatialforcingimplicitspatial,zheng2025tracevlavisualtraceprompting,pertsch2025fastefficientactiontokenization}. However, despite their semantic and visual capabilities, current VLA architectures remain predominantly reactive. Operating frame-by-frame from instantaneous observations, they lack the explicit 3D spatial reasoning and physical foresight required to anticipate the consequences of robot-object and robot-fixture interactions~\cite{zhong2025surveyvisionlanguageactionmodelsaction,huang2026mimicintentjusttrajectories,zhou2026roboreferspatialreferringreasoning}. This reactive myopia frequently leads to compounding execution errors and physical inconsistencies, particularly in spatially demanding, long-horizon manipulation tasks.

To endow reactive policies with physical intuition, a compelling direction is to integrate predictive world models~\cite{liu2025hybridvlacollaborativediffusionautoregression,cen2025worldvlaautoregressiveactionworld}. By forecasting future states, agents can in principle anticipate outcomes before committing to physical execution. Yet, in high-fidelity robotic manipulation, existing world models often suffer from a structural representational flaw: they attempt to forecast the future scene without conditioning on the specific interaction mode. Whether rendering future RGB frames, depth maps, point clouds, or voxel grids, modeling the entire environment forces the network to allocate substantial computational and representational resources to static backgrounds and irrelevant fixtures~\cite{bai2026learningacttaskawarevirtual,qian2026geopredictleveragingpredictivekinematics}. From a representation learning perspective, this unconditional prediction dilutes the model's capacity. As a result, the generated spatial priors become diffuse precisely around the localized regions where fine-grained physical interaction matters most.

\begin{figure*}[t]
    \centering
    \includegraphics[width=\linewidth]{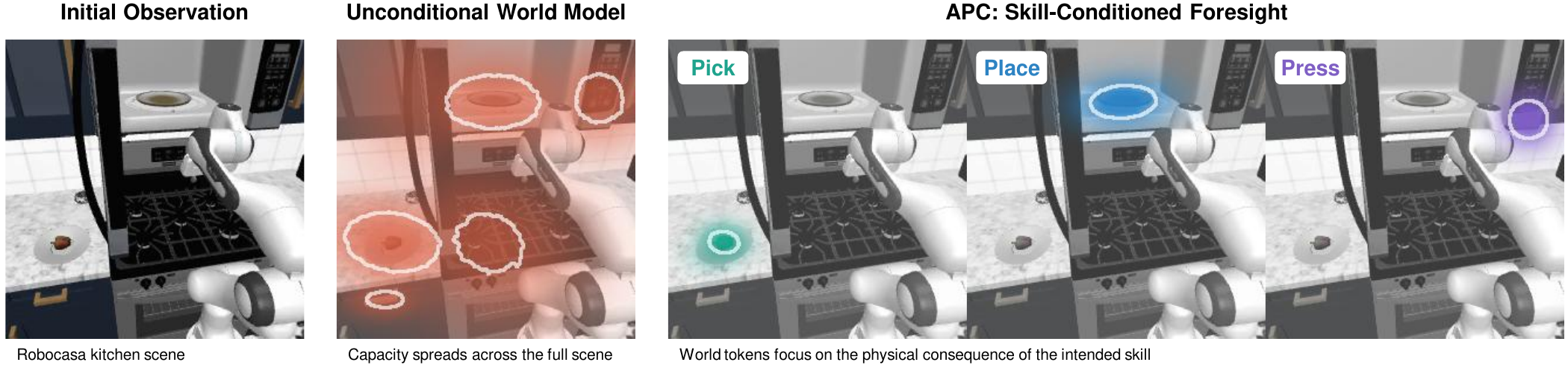}
    \caption{Motivation of skill-conditioned physical foresight. The left part shows the current observation. The middle part illustrates an unconditional world prior, whose predictive capacity is dispersed over multiple candidate interaction regions in the kitchen scene, including the object to pick, the microwave placement region, the microwave button, the stove/control area, and the drawer handle. The right part shows APC's skill-conditioned priors: conditioned on the anticipated macro-skill, the world tokens concentrate on the physical consequence relevant to that skill, such as grasp-relevant object geometry for picking, target-side release geometry for placing, and button/fixture state for pressing.}
    \label{fig:1}
\end{figure*}

This capacity dilution is especially problematic because manipulation dynamics are not uniformly distributed across a scene. They are strongly conditioned on the current macro-skill. As illustrated in Figure~\ref{fig:1}, the same kitchen observation contains many plausible interaction regions, including an object on the counter, a microwave receptacle, an appliance button, a stove region, and a drawer handle. An unconditional world model must spread its predictive attention across these candidates, even though only a small subset is relevant to the intended next skill. In contrast, a skill-conditioned physical prior can focus on the correct local consequence: object and contact geometry for picking, target-side release geometry for placing, or the button state and fixture geometry for pressing. Therefore, an effective physical prior should act as a task-centric spatial filter, suppressing global scene noise and concentrating its representational bandwidth on the transition induced by the agent's intended skill.

Motivated by this insight, we propose \textbf{A}nticipating \textbf{P}hysical \textbf{C}onsequences \textbf{(APC)}, a foresight-augmented VLA framework built upon skill-conditioned world tokens. APC restructures the continuous control pipeline by decoupling macro-level semantic intent from micro-level execution through a latent world bottleneck. Instead of forcing the base policy to map directly from pixels to actions, APC first employs a hierarchical skill planner to infer the macro-skill. Crucially, we introduce a lightweight world token generator that conditions future representations on this anticipated skill. This mechanism encourages the latent bottleneck to encode skill-induced physical transitions while filtering out task-irrelevant global context.

To ensure that these latent tokens acquire genuine, high-precision 3D physical grounding, we introduce two predictive regularizers applied exclusively during training. First, a kinematic track head forces the representation to internalize multi-step robot self-motion constraints. Second, we propose a residual dynamic Gaussian head. By selectively masking static anchors and predicting only the dynamic attribute residuals of task-relevant 3D Gaussians, this module enables localized geometry rendering without requiring full-scene reconstruction. A key advantage of APC is its asymmetric architecture: these computationally intensive 3D geometric and kinematic predictive heads serve strictly as training-time constraints and are discarded during deployment. At inference time, the base VLA policy is conditioned only on the lightweight intent and foresight tokens, preserving the high-frequency control rate required for real-time manipulation.

In summary, our main contributions are as follows:
\begin{itemize}
    \item We identify the representational capacity dilution problem in unconditional world models for robotic manipulation and introduce skill-conditioned physical foresight as a task-centric alternative for focused spatial reasoning.
    \item We propose APC, a foresight-augmented VLA framework that decouples macro-level intent from continuous control through a latent world bottleneck. By conditioning future representations on predicted semantic skills, APC concentrates its capacity on localized physical transitions.
    \item We design a 3D grounding mechanism for the latent bottleneck via multi-step kinematic tracking and a residual dynamic Gaussian head. Combined with asymmetric training and inference, APC equips reactive VLAs with physical foresight while introducing negligible deployment overhead.
\end{itemize}

\section{Related Work}

\noindent\textbf{Vision-Language-Action Models.} Vision-Language-Action (VLA) models have become a strong paradigm for robotic manipulation by mapping language-conditioned visual observations to actions~\cite{hung2025norasmallopensourcedgeneralist,bu2025univlalearningacttaskcentric,zhang2025dreamvlavisionlanguageactionmodeldreamed,tan2025interactiveposttrainingvisionlanguageactionmodels,wang2025vlaadaptereffectiveparadigmtinyscale}. Early systems such as OpenVLA rely on discrete autoregressive action tokenization, which limits control frequency and struggles with continuous multi-modal actions~\cite{kim2024openvlaopensourcevisionlanguageactionmodel}. Recent continuous-action policies, such as $\pi_0$, improve action generation with conditional flow matching~\cite{black2026pi0visionlanguageactionflowmodel}, but they still operate largely as reactive policies conditioned on the current observation. Although spatially enhanced VLAs introduce explicit 3D inputs or auxiliary spatial objectives~\cite{qu2025spatialvlaexploringspatialrepresentations,li2025bridgevlainputoutputalignmentefficient,hu2025videopredictionpolicygeneralist}, they do not explicitly predict how robot-object interactions will change future 3D geometry. APC addresses this gap by augmenting the policy with skill-conditioned physical foresight while preserving efficient continuous control.

\noindent\textbf{Predictive 3D World Modeling.} Future prediction has been widely explored for improving robotic policies, including forecasting RGB frames, depth maps, point-based states, or latent dynamics~\cite{cen2025worldvlaautoregressiveactionworld,zhang2023stormefficientstochastictransformer,hafner2022masteringataridiscreteworld,wu2023unleashinglargescalevideogenerative,hafner2022deephierarchicalplanningpixels,hansen2024tdmpc2scalablerobustworld}. However, many of these methods remain 2D-centric or rely on costly generative prediction, making it difficult to maintain both geometric consistency and real-time control. In parallel, 3D scene representations have evolved from meshes~\cite{10.1145/37402.37422}, voxels~\cite{wu20153dshapenetsdeeprepresentation}, and point clouds~\cite{wu2024ptv3} to neural and explicit representations such as NeRF and 3D Gaussian Splatting~\cite{zhang2026d4rt,ren2024scubeinstantlargescalescene,wu20244dgaussiansplattingrealtime,yan2024streetgaussiansmodelingdynamic}. Recent geometry-aware VLA methods such as GeoPredict use predictive kinematics and 3D Gaussian geometry as training-time supervision to improve spatial reasoning~\cite{qian2026geopredictleveragingpredictivekinematics,jia2026guidedvlaspecifyingtaskrelevantfactors,liu2026geometryaware4dvideogeneration,tian2024predictiveinversedynamicsmodels}. Nevertheless, they primarily rely on trajectory-guided geometric prediction rather than explicitly conditioning future physical priors on semantic skills. APC instead predicts skill-gated residual geometry only in task-relevant regions, using 3D supervision during training without invoking heavy rendering modules at inference.

\section{Methodology}

\begin{figure*}[t]
    \centering
    \includegraphics[width=\linewidth]{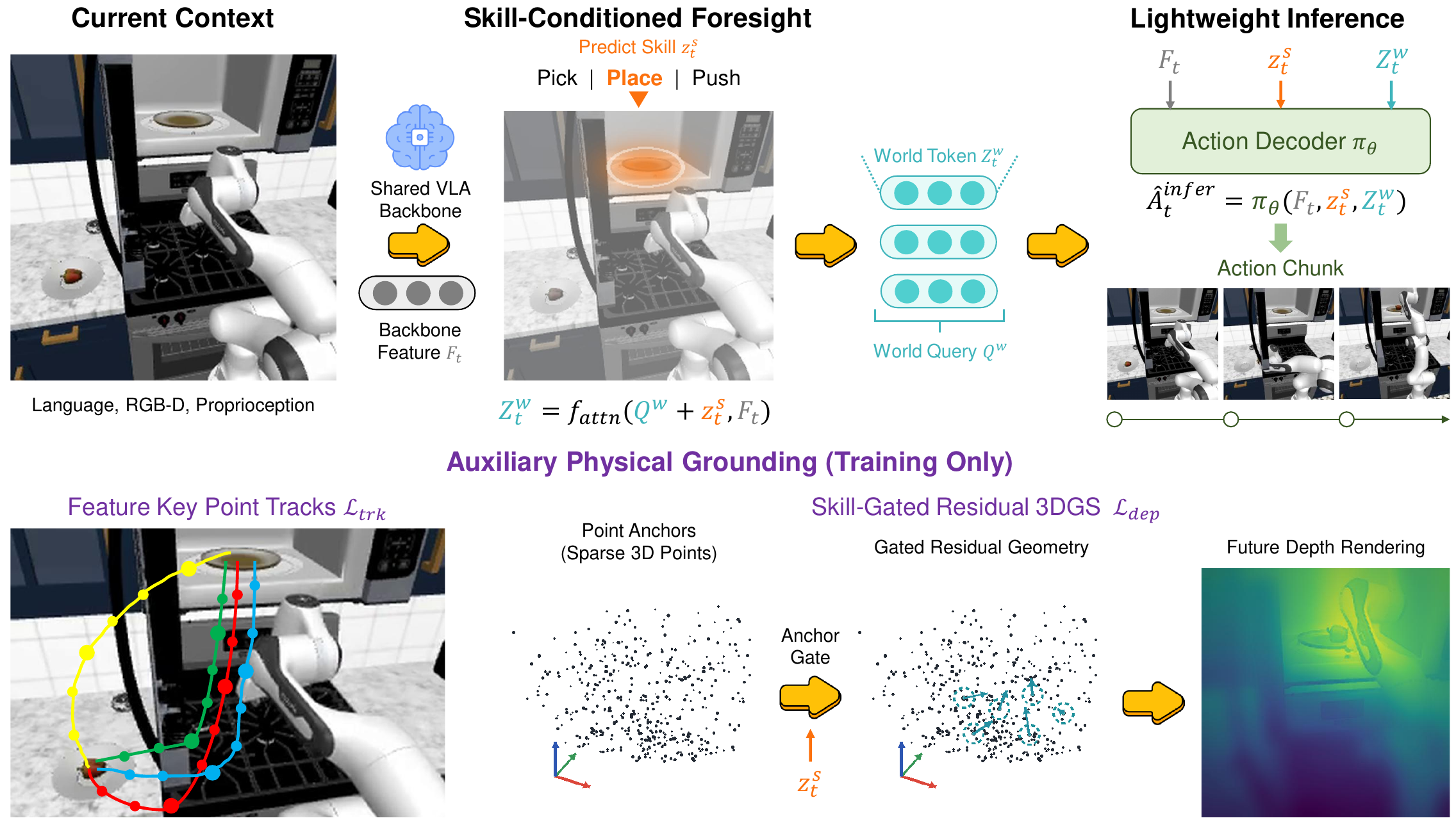}
    \caption{Overview of APC. Given the current language instruction, RGB-D observations, and proprioceptive state, a shared VLA backbone extracts features $F_t$. APC first predicts a macro-skill token $z_t^s$ and injects it into learnable world queries $Q^w$ to obtain skill-conditioned world tokens $Z_t^w$, which encode the anticipated physical consequences of the intended interaction. During training, the latent representation is physically grounded by two auxiliary objectives: future robot keypoint tracking $\mathcal{L}_{trk}$ and skill-gated residual 3D Gaussian prediction with future-depth rendering $\mathcal{L}_{dep}$. At inference, both auxiliary heads are discarded, and the action decoder uses only $(F_t, z_t^s, Z_t^w)$ to generate an action chunk, preserving lightweight real-time control.}
    \label{fig:2}
\end{figure*}

As illustrated in Figure~\ref{fig:2}, we propose \textbf{A}nticipating \textbf{P}hysical \textbf{C}onsequences \textbf{(APC)}, a foresight-augmented VLA framework equipped with skill-conditioned world tokens to anticipate physical consequences in manipulation tasks. Conventional end-to-end continuous policies often suffer from compounding errors due to their reactive nature and lack of explicit 3D spatial reasoning. APC addresses this limitation by explicitly decoupling macro-level semantic intent from micro-level continuous control via a latent world bottleneck. By constraining predictions to skill-induced transitions rather than unconditional full-scene dynamics, our model achieves highly focused spatial reasoning. Notably, the complex 3D geometric predictive modules serve exclusively as training-time supervision, enabling an asymmetric inference process seamlessly suited for real-time robotic deployment. 

\subsection{Preliminary and Shared Backbone}

\noindent\textbf{Problem Setup.} Following the continuous VLA formulation~\cite{kim2024openvlaopensourcevisionlanguageactionmodel,black2026pi0visionlanguageactionflowmodel,intelligence2025pi05visionlanguageactionmodelopenworld}, we aim to learn a robotic policy that maps a language instruction $L$, multi-view RGB-D observations $I_t$, and proprioceptive joint states $q_t$ to a predicted action chunk $\hat{A}_t = [\hat{a}_t^1, \dots, \hat{a}_t^K]$ of length $K$. Instead of learning a purely reactive visuomotor mapping, which often struggles with long-horizon physical consistency, our framework first anticipates localized future physical consequences conditioned on high-level skills, subsequently leveraging this foresight for action generation.

\noindent\textbf{Shared VLA Backbone.} The multi-modal inputs are initially tokenized and processed by a shared Transformer encoder $\Phi$. Specifically, the language instruction is processed via a pre-trained text encoder, while the multi-view visual inputs and proprioceptive states are embedded into dense token sequences. These tokens are seamlessly fused via self- and cross-attention mechanisms to produce a unified sequence of contextual backbone features:
\begin{equation}
F_t = \Phi(L, I_t, q_t),
\end{equation}
where $F_t \in \mathbb{R}^{N \times C}$, with $N$ denoting the total concatenated sequence length and $C$ representing the hidden feature dimension. This shared representation encapsulates both the current geometric layout and the linguistic task context.

\subsection{Skill-Conditioned World Bottleneck}

\noindent\textbf{Skill Planner.} Complex manipulation tasks inherently consist of sequential sub-tasks that demand reasoning over extended temporal horizons. To decouple semantic intent from continuous physical execution, $F_t$ is routed to a skill planner $f_\pi$. A projection network maps the dense features to an unnormalized logit vector $h_t$. The probability of selecting the $c$-th skill is computed via exponential normalization:
\begin{equation}
p_{t,c}^s = \frac{\exp(h_{t,c})}{\sum_{j=1}^S \exp(h_{t,j})},
\end{equation}
where $S$ denotes the total number of predefined macro-skills (e.g., \textit{pick, place, push}). During training, this predicted distribution is supervised by a standard cross-entropy loss against the one-hot ground-truth skill label $y_{t,c}^s$:
\begin{equation}
\mathcal{L}_{skill} = -\sum_{c=1}^{S} y_{t,c}^s \log p_{t,c}^s.
\end{equation}
To ensure train-inference consistency, a compact continuous skill token $z_t^s \in \mathbb{R}^C$ is subsequently derived via a probability-weighted sum of the learnable skill embeddings using the predicted distribution $p_t^s$. This token explicitly encapsulates the operational intent, serving as a vital condition for the ensuing generative processes.

\noindent\textbf{World Token Generator.} Predicting unconditional, full-scene future dynamics is computationally prohibitive and often leads to task-irrelevant hallucinations in the background. To circumvent this, we introduce a latent bottleneck designed to learn localized workspace transitions primarily associated with the current skill. Given a set of learnable shared world queries $Q^w \in \mathbb{R}^{N_w \times C}$, we inject the macro-intent by broadcasting the skill token $z_t^s$ along the sequence dimension and adding it to the queries:
\begin{equation}
\tilde{Q}^w_i = Q^w_i + z_t^s, \quad \forall i \in \{1, \dots, N_w\}.
\end{equation}
Equipped with this intent-conditioned query $\tilde{Q}^w$, a lightweight cross-attention layer $f_{attn}$ derives the dynamic world token $Z_t^w \in \mathbb{R}^{N_w \times C}$:
\begin{equation}
Z_t^w = f_{\mathrm{attn}}(\tilde{Q}^w, F_t),
\end{equation}
where $\tilde{Q}^w$ serves as the query, while the dense backbone features $F_t$ provide both the keys and values. By projecting the rich multi-modal context into $Z_t^w$, the module acts as a strict informational funnel. Since $Z_t^w$ is generated by a single attention block rather than a deep autoregressive model, its computational footprint remains inherently minimal.

\subsection{Train-Time Future Supervision}

To ensure that $Z_t^w$ strictly encodes genuine 3D physical and kinematic regularities rather than exploiting spurious dataset biases, we decode it through two predictive heads. Crucially, these high-capacity rendering modules are applied exclusively during training to shape the latent representation space.

\noindent\textbf{Future Track Head.} At the kinematic level, we force the latent representation to internalize the robot's self-motion constraints and collision avoidance boundaries. We forecast the multi-step 3D trajectories of all $K_p$ robot keypoints over a future horizon $H$. A decoder $f_{trk}$ projects $Z_t^w$ alongside temporal positional encodings $e_\tau$ to predict the future keypoint coordinate matrix $\hat{P}_{t+\tau} \in \mathbb{R}^{K_p \times 3}$:
\begin{equation}
\hat{P}_{t+\tau} = f_{trk}(Z_t^w, e_\tau).
\end{equation}
Let $\hat{p}_{k, t+\tau}$ denote the $k$-th keypoint coordinate from $\hat{P}_{t+\tau}$. This prediction is densely supervised by a tracking loss against the ground-truth future keypoint trajectories $p_{k, t+\tau}^{gt}$:
\begin{equation}
\mathcal{L}_{trk} = \frac{1}{K_p H} \sum_{k=1}^{K_p} \sum_{\tau=1}^{H} \| \hat{p}_{k, t+\tau} - p_{k, t+\tau}^{gt} \|_2^2.
\end{equation}

\noindent\textbf{Skill-Conditioned Transition Gaussian Head.} At the geometric level, we forecast the workspace evolution using a residual 3D Gaussian Splatting formulation~\cite{kerbl20233dgaussiansplattingrealtime}. We first unproject the multi-view depth maps into a dense set of 3D point anchors $P \in \mathbb{R}^{N_a \times 3}$, initialized with basic Gaussian attributes $G_{init}$. To filter out task-irrelevant static backgrounds, an anchor selector evaluates the relevance of each point via a gating network $f_{gate}$ and a sigmoid activation $\sigma$, followed by a hard threshold selection with a hyperparameter $\gamma$, yielding a sparse binary activation mask $M \in \{0, 1\}^{N_a}$:
\begin{equation}
M_i = \mathbb{I} \big( \sigma(f_{gate}(P_i, z_t^s)) > \gamma \big),
\end{equation}
where $\sigma(\cdot)$ denotes the sigmoid function and $\mathbb{I}(\cdot)$ is the indicator function. To enable end-to-end backpropagation through this discrete masking operation, we employ the standard Straight-Through Estimator (STE). Given the dense point anchors $P$, a residual module $f_{gs}$ conditioned on $Z_t^w$ predicts dynamic Gaussian attribute increments $\Delta G_{t+\tau}$ encompassing position offsets, covariance scaling factors, and opacity changes:
\begin{equation}
\Delta G_{t+\tau} = f_{gs}(Z_t^w, P, e_\tau).
\end{equation}
This residual design focuses the representational capacity strictly on physical transitions primarily associated with the current skill. The future 3D scene geometry $G_{t+\tau}$ is updated via a parameter-wise additive operation applied to the initial anchor attributes $G_{init}$, gated by the activation mask:
\begin{equation}
G_{t+\tau} = G_{init} + (M \odot \Delta G_{t+\tau}),
\end{equation}
where $\odot$ denotes broadcast element-wise multiplication along the attribute dimensions. To maintain mathematical validity, this additive update is strictly applied in the unconstrained pre-activation parameter space. This ensures that static background elements remain unaltered.

\noindent\textbf{Future Depth Rendering.} Following the principles of differentiable point-based rendering, we render the predicted future geometric state. To compute the expected future depth $\hat{D}_{t+\tau}(r)$ for a given pixel ray $r$, we define the accumulated transmittance $T_i$ along the ray. It represents the probability that the ray remains unoccluded up to the $i$-th sorted Gaussian primitive:
\begin{equation}
T_i = \prod_{j=1}^{i-1} \big(1 - \alpha_{j, t+\tau}(r)\big),
\end{equation}
where $\alpha_{j, t+\tau}(r)$ denotes the ray-dependent evaluated opacity of the Gaussian. The expected depth is then derived via alpha compositing:
\begin{equation}
\hat{D}_{t+\tau}(r) = \sum_{i \in \mathcal{N}(r)} T_i \alpha_{i, t+\tau}(r) d_{i, t+\tau},
\end{equation}
where $\mathcal{N}(r)$ represents the ordered set of intersecting Gaussians along ray $r$, and $d_{i, t+\tau}$ is the Z-depth of the $i$-th Gaussian center relative to the camera. The geometric predictions are supervised by the ground-truth future depth $D^{gt}_{t+\tau}$ via a spatially masked $L_1$ loss over the operational workspace $\Omega$:
\begin{equation}
\mathcal{L}_{dep} = \frac{1}{H \sum_{r \in \Omega} m_r} \sum_{\tau=1}^{H} \sum_{r \in \Omega} m_r \big| \hat{D}_{t+\tau}(r) - D^{gt}_{t+\tau}(r) \big|,
\end{equation}
where $m_r \in \{0, 1\}$ acts as a spatial filter to exclude invalid background pixels outside the operational bounds. Utilizing depth rather than RGB color eliminates photometric noise and forces the model to learn pure spatial understanding.

\subsection{Action Decoding and Inference}

\noindent\textbf{World-Conditioned Action Decoder.} Equipped with the explicitly encoded multi-modal context, macroscopic intent, and anticipated physical consequences, the final continuous control generation becomes highly informed. A Transformer-based policy $\pi_\theta$ integrates the backbone features $F_t$, the semantic skill token $z_t^s$, and the foresight token $Z_t^w$ to generate the predicted continuous action chunk $\hat{A}_t = [\hat{a}_t^1, \dots, \hat{a}_t^K]$. Predicting a $K$-step chunk effectively mitigates the temporal jitter typically observed in step-by-step autoregressive control. This decoding is optimized via an $L_1$ imitation loss against the ground-truth teacher demonstrations $a_t^{gt, k}$:
\begin{equation}
\mathcal{L}_{act} = \frac{1}{K} \sum_{k=1}^{K} \| \hat{a}_t^k - a_t^{gt, k} \|_1.
\end{equation}

\noindent\textbf{Training Objective.} The entire framework is trained end-to-end. The total objective linearly combines the action imitation loss, the auxiliary skill classification loss, and the predictive latent bottleneck supervisions:
\begin{equation}
\mathcal{L}_{total} = \mathcal{L}_{act} + \lambda_1 \mathcal{L}_{skill} + \lambda_2 \mathcal{L}_{trk} + \lambda_3 \mathcal{L}_{dep},
\end{equation}
where $\lambda_1, \lambda_2, \lambda_3$ are hyperparameters that balance the magnitude of the respective gradient signals.

\noindent\textbf{Asymmetric Inference.} A paramount advantage of our framework lies in its highly asymmetric architecture deployed during inference. Specifically, the computationally intensive $H$-step future kinematic tracking head and the parameter-heavy 3D transition Gaussian decoding and rendering processes are completely discarded. The generation of the predictive world token $Z_t^w$ relies solely on a lightweight cross-attention layer over the already computed backbone features, introducing negligible latency overhead:
\begin{equation}
\hat{A}_t^{\mathrm{infer}} = \pi_\theta \Big( F_t,\, z_t^s,\, Z_t^w \Big),\; Z_t^w = f_{\mathrm{attn}}\Big(Q^w + z_t^s,\, F_t\Big).
\end{equation}
By conditioning the base VLA exclusively on the distilled compact tokens $z_t^s$ and $Z_t^w$, the policy successfully maintains the high-frequency control rate indispensable for real-time dynamic manipulation, while seamlessly inheriting the robust 3D spatial foresight established during the training phase. Our VLA backbone is $\pi_{0.5}$~\cite{intelligence2025pi05visionlanguageactionmodelopenworld}, implementation details are provided in the Appendix section.

\section{Experiments}

\subsection{Simulation Experiments}

\begin{table*}[t]
\centering
\small
\begin{tabular}{l|cccccccccccc} 
\toprule
\multirow{2}{*}{\textbf{Method}} & \textbf{PnP} & \textbf{PnP} & \textbf{PnP} & \textbf{PnP} & \textbf{PnP} & \textbf{PnP} & \textbf{PnP} & \textbf{PnP} & \textbf{CM} & \textbf{CM} & \textbf{CB} & \multirow{2}{*}{\textbf{TSS}} \\
 & \textbf{CTC1} & \textbf{CTC2} & \textbf{CTS1} & \textbf{STC1} & \textbf{CTS2} & \textbf{STC2} & \textbf{CTM} & \textbf{MTC} & \textbf{SU} & \textbf{SV} & \textbf{PS} & \\ 
\midrule

BC-Transformer & 6.0 & 2.0 & 2.0 & 8.0 & 2.0 & 6.0 & 2.0 & 2.0 & 0.0 & 22.0 & 48.0 & 54.0 \\

GWM & 4.0 & \textbf{18.0} & 20.0 & 22.0 & 2.0 & 18.0 & 14.0 & 20.0 & 16.0 & 36.0 & \textbf{76.0} & \textbf{72.0} \\

$\pi_0$ & 24.0 & 6.8 & 26.8 & 15.6 & 11.2 & 12.8 & 6.8 & 7.6 & 18.4 & 33.6 & 74.0 & 69.6 \\

$\pi_{0.5}$ & 23.2 & 10.4 & 25.6 & 24.4 & 13.2 & 21.2 & 12.0 & 15.2 & 22.4 & 41.2 & 71.6 & 70.8 \\

Geopredict & 32.4 & 8.8 & \textbf{27.6} & 31.2 & 20.4 & 28.8 & 14.4 & 18.0 & 28.4 & 49.2 & 67.6 & 70.8 \\

\textbf{APC (Ours)} & \textbf{34.0} & 11.6 & 27.2 & \textbf{39.6} & \textbf{24.0} & \textbf{37.6} & \textbf{19.6} & \textbf{25.2} & \textbf{33.2} & \textbf{56.0} & 69.6 & 71.6 \\

\midrule
\textbf{Average Success Rate} & 
\textbf{OSD} &
\textbf{CSD} &
\textbf{ODD} &
\textbf{CDD} &
\textbf{OD} &
\textbf{CD} &
\textbf{TNSF} &
\textbf{TFSF} &
\textbf{TNS} &
\textbf{TFS} &
\textbf{TNM} &
\textbf{TFM} \\
\midrule

\multicolumn{1}{c|}{28.8} & 46.0 & 56.0 & 28.0 & 28.0 & 42.0 & 80.0 & 38.0 & 50.0 & 32.0 & 4.0 & 62.0 & 70.0\\

\multicolumn{1}{c|}{39.2} & \textbf{58.0} & 54.0 & 28.0 & 50.0 & 56.0 & 80.0 & 52.0 & 44.0 & 46.0 & \textbf{22.0} & 64.0 & 70.0\\

\multicolumn{1}{c|}{42.3} & 40.8 & \textbf{82.0} & 55.2 & 69.2 & 66.4 & 96.0 & 43.6 & 86.0 & 43.2 & 6.0 & 59.6 & 60.0\\

\multicolumn{1}{c|}{46.2} & 44.8 & 74.0 & 62.8 & 64.8 & 68.8 & 92.4 & 58.8 & 80.8 & 51.6 & 13.2 & 72.0 & 72.8\\

\multicolumn{1}{c|}{52.4} & 40.4 & 78.8 & 87.2 & \textbf{70.0} & 77.6 & \textbf{96.8} & 72.4 & \textbf{94.8} & 60.0 & 13.2 & 84.8 & 82.8\\

\multicolumn{1}{c|}{\textbf{56.2}} & 42.8 & 76.0 & \textbf{92.8} & 67.6 & \textbf{79.6} & 94.8 & \textbf{83.6} & 92.0 & \textbf{66.8} & 19.2 & \textbf{92.8} & \textbf{91.2}\\

\bottomrule
\end{tabular}
\caption{RoboCasa Simulation Benchmark Results. The model we propose secures the top average success rate, significantly outperforming all baselines. See Appendix for detailed sub-task definitions.}
\label{tab:robocasa}
\end{table*}

\begin{table*}[t]
\centering
\small
\setlength{\tabcolsep}{4.8pt}
\begin{tabular}{l|ccccccc|cccc|c}
\toprule

\multicolumn{1}{l|}{}
& \multicolumn{7}{c|}{\textbf{Perturbation Dimensions}}
& \multicolumn{4}{c|}{\textbf{Task Suites}}
& \\

\cmidrule(lr){2-8}\cmidrule(lr){9-12}

\textbf{Model}
& \textbf{Camera}
& \textbf{Robot}
& \textbf{Language}
& \textbf{Light}
& \textbf{Background}
& \textbf{Noise}
& \textbf{Layout}
& \textbf{Spatial}
& \textbf{Object}
& \textbf{Goal}
& \textbf{Long}
& \textbf{Total} \\
\midrule

OpenVLA & 0.8 & 3.5 & 23.0 & 8.1 & 34.8 & 15.2 & 28.5 & 19.4 & 14.0 & 15.1 & 14.3 & 15.6 \\

OpenVLA-OFT & 56.4 & 31.9 & \textbf{79.5} & 88.7 & \textbf{93.3} & 75.8 & 74.2 & 84.0 & 66.5 & 63.0 & 66.4 & 69.6 \\

NORA & 2.2  & 37.0 & 65.1 & 45.7 & 58.6 & 12.8 & 62.1 & 47.6 & 34.4 & 38.8 & 36.3 & 39.0 \\

WorldVLA & 0.1  & 27.9 & 41.6 & 43.7 & 17.1 & 10.9 & 38.0 & 32.5 & 28.6 & 31.8 & 8.2  & 25.0 \\

UniVLA & 1.8  & 46.2 & 69.6 & 69.0 & 81.0 & 21.2 & 31.9 & 55.5 & 36.7 & 40.7 & 39.9 & 43.9 \\

$\pi_0$-Fast & 65.1 & 21.6 & 61.0 & 73.2 & 73.2 & 74.4 & 68.8 & 74.4 & 72.7 & 57.5 & 43.4 & 61.6 \\

RIPT-VLA  & 55.2 & 31.2 & 77.6 & 88.4 & 91.6 & 73.5 & 74.2 & 85.8 & 64.3 & 58.0 & 67.5 & 68.4 \\

DreamVLA & 65.0 & 40.9 & 63.5 & 85.7 & 82.7 & 85.0 & 74.0 & 79.7 & 79.0 & 61.7 & 59.8 & 69.9 \\

AdaMoE  & 53.8 & 17.5 & 20.6 & 73.7 & 73.8 & 58.6 & 65.8 & 51.0 & 57.9 & 53.3 & 38.1 & 50.1 \\

Spatial Forcing  & 20.1 & 13.4 & 40.9 & 29.1 & 33.4 & 25.7 & 39.3 & 52.9 & 31.0 & 28.2 & 5.4  & 29.1 \\

VLA-Adapter & 36.2 & 37.9 & 74.6 & 70.6 & 76.1 & 58.0 & 69.7 & 85.0 & 46.3 & 56.0 & 50.4 & 59.1 \\

$\pi_0$ & 62.3 & 39.8 & 63.1 & 86.0 & 82.8 & 82.4 & 69.6 & 77.7 & 74.1 & 61.4 & 60.1 & 68.2 \\

$\pi_{0.5}$ & 67.8 & 43.6 & 71.2 & 88.5 & 86.4 & 84.1 & 73.5 & 82.6 & 78.5 & 65.3 & 64.8 & 72.4 \\

\midrule

\textbf{APC (Ours)} & \textbf{72.4} & \textbf{51.8} & 78.4 & \textbf{90.6} & 91.2 & \textbf{88.9} & \textbf{81.7} & \textbf{91.3} & \textbf{85.6} & \textbf{72.4} & \textbf{76.8} & \textbf{80.6} \\

\bottomrule
\end{tabular}
\caption{LIBERO-Plus Simulation Benchmark Results. Our proposed model achieves the highest average success rate, with a significant boost compared to its base model $\pi_{0.5}$.}
\label{tab:libero_plus}
\end{table*}

\noindent\textbf{RoboCasa}~\cite{nasiriany2024robocasalargescalesimulationeveryday} is a benchmark that features 24 complex long-horizon everyday tasks in kitchen environments. We adopt the challenging Human-50 few-shot setting. We follow the standard protocol by evaluating our model over 50 trials per task across five distinct scenes. As shown in Table~\ref{tab:robocasa}, we compare our method with the most advanced baselines. This evaluation is conducted exclusively on unseen object instances, and includes scenes with unseen styles that were never encountered during training.

\noindent\textbf{LIBERO-Plus}~\cite{fei2025liberoplusindepthrobustnessanalysis} is a robustness-oriented benchmark built upon LIBERO~\cite{liu2023liberobenchmarkingknowledgetransfer}. It introduces perturbations along seven dimensions: camera viewpoint, robot initial state, language variation, lighting condition, background texture, sensor noise, and object layout to expose failure modes under generalization scenario beyond in-domain evaluation. We compare with state-of-the-art baselines in Table~\ref{tab:libero_plus}. The primary metric for all the tests is Task Success Rate (\%).

\subsection{Real-World Experiments}

\begin{figure}[t]
    \centering
    \includegraphics[width=\linewidth]{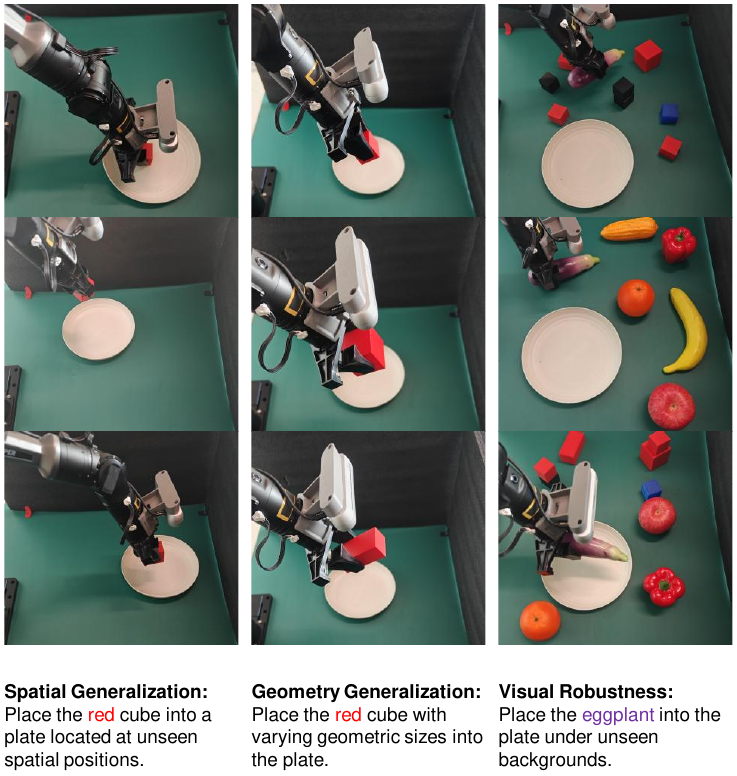}
    \caption{Real-world Evaluation Suite. Each column represents different trials of the same task.}
    \label{fig:3}
\end{figure}

\begin{table}[t]
\centering
\small
\begin{tabular*}{\linewidth}{@{\extracolsep{\fill}}l|ccc}
\toprule
\textbf{Method} & \textbf{Spatial} & \textbf{Geometry} & \textbf{Robustness}\\
\midrule
$\pi_0$ & 60.0 & 50.0 & 30.0  \\
$\pi_{0.5}$ & 75.0 & 70.0 & 55.0  \\
APC (Ours) & 90.0 & 100.0 & 85.0 \\
\bottomrule
\end{tabular*}
\caption{Real-World Experiment Results. Task success rates (\%) across three settings: Spatial, Geometry, and Robustness.}
\label{tab:real}
\end{table}

To evaluate APC’s efficacy on real-world tasks requiring precise 3D reasoning, we use an evaluation suite (Figure~\ref{fig:3}). This suite includes three task categories, using 50 expert trajectories per category for training. Each policy is evaluated for 20 trials per category, where success is defined as grasping the target object and placing it in the correct position. Results are summarized in Table~\ref{tab:real}. 

\noindent\textbf{Spatial Generalization:} The robot is instructed to place the red cube into a plate. We evaluate the policy with the plate located at positions unseen during training, testing its ability to generalize to novel target locations. 

\noindent\textbf{Geometry Generalization:} During the 20 evaluation trials, the model must grasp four distinct object types: a small cube, a medium cube, a large cube, and a rectangular prism. Critically, the test set includes cubes with dimensions not seen during training. Furthermore, the rectangular prism is tested in its three stable orientations, requiring the policy to adapt its grasp approach based on the perceived object geometry. 

\noindent\textbf{Visual Robustness:} This task evaluates the policy’s resilience to visual distractors. The robot must place the eggplant into the plate while novel and task-irrelevant objects are introduced into the background of the scene, which were absent during training.

\subsection{Ablation Study}

\begin{table}[t]
\centering
\small
\setlength{\tabcolsep}{3.2pt}
\begin{tabular}{lcccccc}
\toprule
 & Base & Skill & World & S-World & +Pred & APC \\
\midrule
Skill Token & $\times$ & $\checkmark$ & $\times$ & $\checkmark$ & $\checkmark$ & $\checkmark$ \\
World Token & $\times$ & $\times$ & $\checkmark$ & $\checkmark$ & $\checkmark$ & $\checkmark$ \\
Skill Cond. & $\times$ & $\times$ & $\times$ & $\checkmark$ & $\checkmark$ & $\checkmark$ \\
Track Sup. & $\times$ & $\times$ & $\times$ & $\times$ & $\checkmark$ & $\checkmark$ \\
Depth Sup. & $\times$ & $\times$ & $\times$ & $\times$ & $\checkmark$ & $\checkmark$ \\
Skill-Gated 3DGS & $\times$ & $\times$ & $\times$ & $\times$ & $\times$ & $\checkmark$ \\
\midrule
Average SR & 72.4 & 73.2 & 73.7 & 75.4 & 78.2 & 80.6 \\
\bottomrule
\end{tabular}
\caption{Component ablation of APC. Results denote the average success rate across all evaluation tasks.}
\label{tab:component}
\end{table}

\noindent\textbf{Component Contributions.}
Table~\ref{tab:component} shows a steady improvement from the 72.4\% base policy to the full APC model at 80.6\%. Adding only a skill token or an unconditional world token brings limited gains, reaching 73.2\% and 73.7\%, respectively. In contrast, conditioning the world token on the predicted skill raises the success rate to 75.4\%, giving a larger 3.0\% improvement over the base model. This indicates that APC benefits more from skill-dependent foresight than from simply adding extra latent tokens. Training-time future supervision further improves the result to 78.2\%, showing that kinematic tracking and depth prediction make the latent bottleneck more physically grounded. The final skill-gated 3DGS design reaches 80.6\%, suggesting that localizing geometry prediction to skill-relevant dynamic regions is more effective than using predictive supervision alone.

\begin{table}[t]
\centering
\begin{tabular*}{\linewidth}{@{\extracolsep{\fill}}l|cccc}
\toprule
Metric & OpenVLA & $\pi_0$ & $\pi_{0.5}$ & APC (Ours) \\
\midrule
ASR & 15.6 & 68.2 & 72.4 & 80.6 \\
FPS & 1.1 & 13.7 & 13.2 & 12.6 \\
\bottomrule
\end{tabular*}
\caption{Comparison of average success rate and inference efficiency, each baseline keeps its standard inference recipe.}
\label{tab:efficiency}
\end{table}

\noindent\textbf{Asymmetric Inference Efficiency.} Table~\ref{tab:efficiency} compares APC with representative VLA baselines in terms of average success rate and policy inference speed. Although APC introduces future kinematic tracking and residual 3D Gaussian depth rendering during training, these predictive heads are discarded at deployment. The inference pathway only retains the lightweight skill planner, skill-conditioned world-token generator, and action decoder. As a result, APC is expected to preserve nearly the same control frequency as the $\pi_{0.5}$ backbone, with FPS decreasing only modestly from 13.2 Hz to 12.6 Hz. Expensive 3D physical supervision improves the learned representation during training, while real-time inference remains close to the base continuous-action policy.

\subsection{Qualitative Analysis}

\begin{figure}[t]
    \centering
    \includegraphics[width=\linewidth]{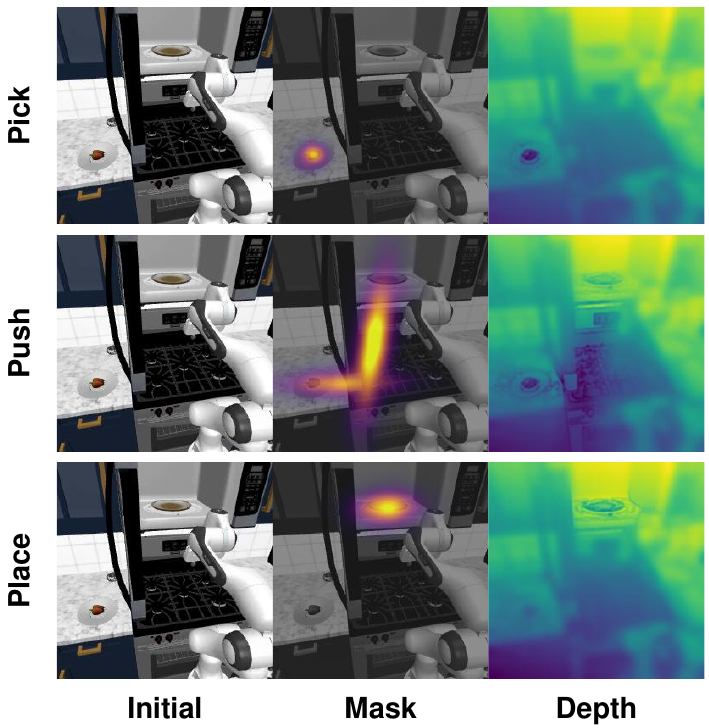}
    \caption{Qualitative visualization of skill-conditioned physical foresight. Columns show the initial observation, dynamic anchor mask, and rendered future depth.}
    \label{fig:qual_skill}
\end{figure}

Figure~\ref{fig:qual_skill} visualizes the skill-conditioned physical foresight learned by APC from the same initial observation. The middle column shows the dynamic anchor mask produced by the skill-conditioned gate in the residual Gaussian head. For the pick skill, APC concentrates the activated anchors around the manipulated object, where grasp-relevant geometry is most critical. For the push skill, the activation forms a continuous transition region that covers the expected two-stage displacement, first moving laterally and then toward the target area. For the place skill, the activation shifts to the target receptacle, where accurate release geometry is required. The right column shows the corresponding rendered future depth: regions selected by the mask retain sharper geometric detail, whereas task-irrelevant background remains coarse. This indicates that the latent world bottleneck does not encode a generic full-scene future, but instead forms a task-centric spatial prior aligned with the anticipated physical consequence.

\section{Conclusion}

We presented APC, a foresight-augmented VLA framework enhancing continuous-action policies with skill-conditioned physical priors. By forecasting robot trajectories and localized workspace geometry via a latent world bottleneck and residual dynamic Gaussians, APC introduces focused spatial reasoning into the transformer while keeping inference lightweight. Extensive experiments show consistent superiority over strong baselines in tasks requiring precise 3D reasoning, geometric robustness and long-horizon physical consistency. While the reliance on predefined macro-skill vocabularies presents scaling challenges for entirely open-ended instructions, the rapid advancement of unsupervised continuous skill extraction mitigates these concerns. Ultimately, our asymmetric, training-time predictive supervision provides a promising direction for reliable, geometry-aware, and grounded VLA controllers.

\bibliography{aaai2027}

@misc{fei2025liberoplusindepthrobustnessanalysis,
      title={LIBERO-Plus: In-depth Robustness Analysis of Vision-Language-Action Models}, 
      author={Senyu Fei and Siyin Wang and Junhao Shi and Zihao Dai and Jikun Cai and Pengfang Qian and Li Ji and Xinzhe He and Shiduo Zhang and Zhaoye Fei and Jinlan Fu and Jingjing Gong and Xipeng Qiu},
      year={2025},
      eprint={2510.13626},
      archivePrefix={arXiv},
      primaryClass={cs.RO},
      url={https://arxiv.org/abs/2510.13626}, 
}

@misc{nasiriany2024robocasalargescalesimulationeveryday,
      title={RoboCasa: Large-Scale Simulation of Everyday Tasks for Generalist Robots}, 
      author={Soroush Nasiriany and Abhiram Maddukuri and Lance Zhang and Adeet Parikh and Aaron Lo and Abhishek Joshi and Ajay Mandlekar and Yuke Zhu},
      year={2024},
      eprint={2406.02523},
      archivePrefix={arXiv},
      primaryClass={cs.RO},
      url={https://arxiv.org/abs/2406.02523}, 
}

@misc{liu2023liberobenchmarkingknowledgetransfer,
      title={LIBERO: Benchmarking Knowledge Transfer for Lifelong Robot Learning}, 
      author={Bo Liu and Yifeng Zhu and Chongkai Gao and Yihao Feng and Qiang Liu and Yuke Zhu and Peter Stone},
      year={2023},
      eprint={2306.03310},
      archivePrefix={arXiv},
      primaryClass={cs.AI},
      url={https://arxiv.org/abs/2306.03310}, 
}

@misc{kim2024openvlaopensourcevisionlanguageactionmodel,
      title={OpenVLA: An Open-Source Vision-Language-Action Model}, 
      author={Moo Jin Kim and Karl Pertsch and Siddharth Karamcheti and Ted Xiao and Ashwin Balakrishna and Suraj Nair and Rafael Rafailov and Ethan Foster and Grace Lam and Pannag Sanketi and Quan Vuong and Thomas Kollar and Benjamin Burchfiel and Russ Tedrake and Dorsa Sadigh and Sergey Levine and Percy Liang and Chelsea Finn},
      year={2024},
      eprint={2406.09246},
      archivePrefix={arXiv},
      primaryClass={cs.RO},
      url={https://arxiv.org/abs/2406.09246}, 
}

@misc{black2026pi0visionlanguageactionflowmodel,
      title={$\pi_0$: A Vision-Language-Action Flow Model for General Robot Control}, 
      author={Kevin Black and Noah Brown and Danny Driess and Adnan Esmail and Michael Equi and Chelsea Finn and Niccolo Fusai and Lachy Groom and Karol Hausman and Brian Ichter and Szymon Jakubczak and Tim Jones and Liyiming Ke and Sergey Levine and Adrian Li-Bell and Mohith Mothukuri and Suraj Nair and Karl Pertsch and Lucy Xiaoyang Shi and James Tanner and Quan Vuong and Anna Walling and Haohuan Wang and Ury Zhilinsky},
      year={2026},
      eprint={2410.24164},
      archivePrefix={arXiv},
      primaryClass={cs.LG},
      url={https://arxiv.org/abs/2410.24164}, 
}

@misc{intelligence2025pi05visionlanguageactionmodelopenworld,
      title={$\pi_{0.5}$: a Vision-Language-Action Model with Open-World Generalization}, 
      author={Physical Intelligence and Kevin Black and Noah Brown and James Darpinian and Karan Dhabalia and Danny Driess and Adnan Esmail and Michael Equi and Chelsea Finn and Niccolo Fusai and Manuel Y. Galliker and Dibya Ghosh and Lachy Groom and Karol Hausman and Brian Ichter and Szymon Jakubczak and Tim Jones and Liyiming Ke and Devin LeBlanc and Sergey Levine and Adrian Li-Bell and Mohith Mothukuri and Suraj Nair and Karl Pertsch and Allen Z. Ren and Lucy Xiaoyang Shi and Laura Smith and Jost Tobias Springenberg and Kyle Stachowicz and James Tanner and Quan Vuong and Homer Walke and Anna Walling and Haohuan Wang and Lili Yu and Ury Zhilinsky},
      year={2025},
      eprint={2504.16054},
      archivePrefix={arXiv},
      primaryClass={cs.LG},
      url={https://arxiv.org/abs/2504.16054}, 
}

@misc{kerbl20233dgaussiansplattingrealtime,
      title={3D Gaussian Splatting for Real-Time Radiance Field Rendering}, 
      author={Bernhard Kerbl and Georgios Kopanas and Thomas Leimkühler and George Drettakis},
      year={2023},
      eprint={2308.04079},
      archivePrefix={arXiv},
      primaryClass={cs.GR},
      url={https://arxiv.org/abs/2308.04079}, 
}

@misc{brohan2023rt1roboticstransformerrealworld,
      title={RT-1: Robotics Transformer for Real-World Control at Scale}, 
      author={Anthony Brohan and Noah Brown and Justice Carbajal and Yevgen Chebotar and Joseph Dabis and Chelsea Finn and Keerthana Gopalakrishnan and Karol Hausman and Alex Herzog and Jasmine Hsu and Julian Ibarz and Brian Ichter and Alex Irpan and Tomas Jackson and Sally Jesmonth and Nikhil J Joshi and Ryan Julian and Dmitry Kalashnikov and Yuheng Kuang and Isabel Leal and Kuang-Huei Lee and Sergey Levine and Yao Lu and Utsav Malla and Deeksha Manjunath and Igor Mordatch and Ofir Nachum and Carolina Parada and Jodilyn Peralta and Emily Perez and Karl Pertsch and Jornell Quiambao and Kanishka Rao and Michael Ryoo and Grecia Salazar and Pannag Sanketi and Kevin Sayed and Jaspiar Singh and Sumedh Sontakke and Austin Stone and Clayton Tan and Huong Tran and Vincent Vanhoucke and Steve Vega and Quan Vuong and Fei Xia and Ted Xiao and Peng Xu and Sichun Xu and Tianhe Yu and Brianna Zitkovich},
      year={2023},
      eprint={2212.06817},
      archivePrefix={arXiv},
      primaryClass={cs.RO},
      url={https://arxiv.org/abs/2212.06817}, 
}

@InProceedings{pmlr-v229-zitkovich23a,
  title ={RT-2: Vision-Language-Action Models Transfer Web Knowledge to Robotic Control},
  author ={Zitkovich, Brianna and Yu, Tianhe and Xu, Sichun and Xu, Peng and Xiao, Ted and Xia, Fei and Wu, Jialin and Wohlhart, Paul and Welker, Stefan and Wahid, Ayzaan and Vuong, Quan and Vanhoucke, Vincent and Tran, Huong and Soricut, Radu and Singh, Anikait and Singh, Jaspiar and Sermanet, Pierre and Sanketi, Pannag R. and Salazar, Grecia and Ryoo, Michael S. and Reymann, Krista and Rao, Kanishka and Pertsch, Karl and Mordatch, Igor and Michalewski, Henryk and Lu, Yao and Levine, Sergey and Lee, Lisa and Lee, Tsang-Wei Edward and Leal, Isabel and Kuang, Yuheng and Kalashnikov, Dmitry and Julian, Ryan and Joshi, Nikhil J. and Irpan, Alex and Ichter, Brian and Hsu, Jasmine and Herzog, Alexander and Hausman, Karol and Gopalakrishnan, Keerthana and Fu, Chuyuan and Florence, Pete and Finn, Chelsea and Dubey, Kumar Avinava and Driess, Danny and Ding, Tianli and Choromanski, Krzysztof Marcin and Chen, Xi and Chebotar, Yevgen and Carbajal, Justice and Brown, Noah and Brohan, Anthony and Arenas, Montserrat Gonzalez and Han, Kehang},
  booktitle = 	 {Proceedings of The 7th Conference on Robot Learning},
  pages = 	 {2165--2183},
  year = 	 {2023},
  editor = 	 {Tan, Jie and Toussaint, Marc and Darvish, Kourosh},
  volume = 	 {229},
  series = 	 {Proceedings of Machine Learning Research},
  month = 	 {06--09 Nov},
  publisher =    {PMLR},
  url = 	 {https://proceedings.mlr.press/v229/zitkovich23a.html},
}

@misc{li2024cogactfoundationalvisionlanguageactionmodel,
      title={CogACT: A Foundational Vision-Language-Action Model for Synergizing Cognition and Action in Robotic Manipulation}, 
      author={Qixiu Li and Yaobo Liang and Zeyu Wang and Lin Luo and Xi Chen and Mozheng Liao and Fangyun Wei and Yu Deng and Sicheng Xu and Yizhong Zhang and Xiaofan Wang and Bei Liu and Jianlong Fu and Jianmin Bao and Dong Chen and Yuanchun Shi and Jiaolong Yang and Baining Guo},
      year={2024},
      eprint={2411.19650},
      archivePrefix={arXiv},
      primaryClass={cs.RO},
      url={https://arxiv.org/abs/2411.19650}, 
}

@inproceedings{zheng2025universal,
  title={Universal actions for enhanced embodied foundation models},
  author={Zheng, Jinliang and Li, Jianxiong and Liu, Dongxiu and Zheng, Yinan and Wang, Zhihao and Ou, Zhonghong and Liu, Yu and Liu, Jingjing and Zhang, Ya-Qin and Zhan, Xianyuan},
  booktitle={Proceedings of the Computer Vision and Pattern Recognition Conference},
  pages={22508--22519},
  year={2025}
}

@INPROCEEDINGS{11448986,
  author={Lu, Guanxing and Jia, Baoxiong and Li, Puhao and Chen, Yixin and Wang, Ziwei and Tang, Yansong and Huang, Siyuan},
  booktitle={2025 IEEE/CVF International Conference on Computer Vision (ICCV)}, 
  title={GWM: Towards Scalable Gaussian World Models for Robotic Manipulation}, 
  year={2025},
  volume={},
  number={},
  pages={9263-9274},
  doi={10.1109/ICCV51701.2025.00865},
  ISSN={2380-7504},
  month={Oct},
}

@misc{zhong2025surveyvisionlanguageactionmodelsaction,
      title={A Survey on Vision-Language-Action Models: An Action Tokenization Perspective}, 
      author={Yifan Zhong and Fengshuo Bai and Shaofei Cai and Xuchuan Huang and Zhang Chen and Xiaowei Zhang and Yuanfei Wang and Shaoyang Guo and Tianrui Guan and Ka Nam Lui and Zhiquan Qi and Yitao Liang and Yuanpei Chen and Yaodong Yang},
      year={2025},
      eprint={2507.01925},
      archivePrefix={arXiv},
      primaryClass={cs.RO},
      url={https://arxiv.org/abs/2507.01925}, 
}

@misc{zhang2026atomicvlaunlockingpotentialatomic,
      title={AtomicVLA: Unlocking the Potential of Atomic Skill Learning in Robots}, 
      author={Likui Zhang and Tao Tang and Zhihao Zhan and Xiuwei Chen and Zisheng Chen and Jianhua Han and Jiangtong Zhu and Pei Xu and Hang Xu and Hefeng Wu and Liang Lin and Xiaodan Liang},
      year={2026},
      eprint={2603.07648},
      archivePrefix={arXiv},
      primaryClass={cs.RO},
      url={https://arxiv.org/abs/2603.07648}, 
}

@misc{liu2025hybridvlacollaborativediffusionautoregression,
      title={HybridVLA: Collaborative Diffusion and Autoregression in a Unified Vision-Language-Action Model}, 
      author={Jiaming Liu and Hao Chen and Pengju An and Zhuoyang Liu and Renrui Zhang and Chenyang Gu and Xiaoqi Li and Ziyu Guo and Sixiang Chen and Mengzhen Liu and Chengkai Hou and Mengdi Zhao and KC alex Zhou and Pheng-Ann Heng and Shanghang Zhang},
      year={2025},
      eprint={2503.10631},
      archivePrefix={arXiv},
      primaryClass={cs.CV},
      url={https://arxiv.org/abs/2503.10631}, 
}

@misc{bai2026learningacttaskawarevirtual,
      title={Learning to See and Act: Task-Aware Virtual View Exploration for Robotic Manipulation}, 
      author={Yongjie Bai and Zhouxia Wang and Yang Liu and Kaijun Luo and Yifan Wen and Mingtong Dai and Weixing Chen and Ziliang Chen and Lingbo Liu and Guanbin Li and Liang Lin},
      year={2026},
      eprint={2508.05186},
      archivePrefix={arXiv},
      primaryClass={cs.RO},
      url={https://arxiv.org/abs/2508.05186}, 
}

@misc{qian2026geopredictleveragingpredictivekinematics,
      title={GeoPredict: Leveraging Predictive Kinematics and 3D Gaussian Geometry for Precise VLA Manipulation}, 
      author={Jingjing Qian and Boyao Han and Chen Shi and Lei Xiao and Long Yang and Shaoshuai Shi and Li Jiang},
      year={2026},
      eprint={2512.16811},
      archivePrefix={arXiv},
      primaryClass={cs.CV},
      url={https://arxiv.org/abs/2512.16811}, 
}

@misc{cen2025worldvlaautoregressiveactionworld,
      title={WorldVLA: Towards Autoregressive Action World Model}, 
      author={Jun Cen and Chaohui Yu and Hangjie Yuan and Yuming Jiang and Siteng Huang and Jiayan Guo and Xin Li and Yibing Song and Hao Luo and Fan Wang and Deli Zhao and Hao Chen},
      year={2025},
      eprint={2506.21539},
      archivePrefix={arXiv},
      primaryClass={cs.RO},
      url={https://arxiv.org/abs/2506.21539}, 
}

@misc{jia2026guidedvlaspecifyingtaskrelevantfactors,
      title={GuidedVLA: Specifying Task-Relevant Factors via Plug-and-Play Action Attention Specialization}, 
      author={Xiaosong Jia and Bowen Yang and Zuhao Ge and Xian Nie and Yuchen Zhou and Cunxin Fan and Yufeng Li and Yilin Chai and Chao Jing and Zijian Liang and Qingwen Bu and Haidong Cao and Chao Wu and Qifeng Li and Zhenjie Yang and Chenhe Zhang and Hongyang Li and Zuxuan Wu and Junchi Yan and Yu-Gang Jiang},
      year={2026},
      eprint={2605.12369},
      archivePrefix={arXiv},
      primaryClass={cs.RO},
      url={https://arxiv.org/abs/2605.12369}, 
}

@misc{zhang2023stormefficientstochastictransformer,
      title={STORM: Efficient Stochastic Transformer based World Models for Reinforcement Learning}, 
      author={Weipu Zhang and Gang Wang and Jian Sun and Yetian Yuan and Gao Huang},
      year={2023},
      eprint={2310.09615},
      archivePrefix={arXiv},
      primaryClass={cs.LG},
      url={https://arxiv.org/abs/2310.09615}, 
}

@inproceedings{wu2024ptv3,
    title={Point Transformer V3: Simpler, Faster, Stronger},
    author={Wu, Xiaoyang and Jiang, Li and Wang, Peng-Shuai and Liu, Zhijian and Liu, Xihui and Qiao, Yu and Ouyang, Wanli and He, Tong and Zhao, Hengshuang},
    booktitle={CVPR},
    year={2024}
}

@inproceedings{zhang2026d4rt,
  title={Efficiently Reconstructing Dynamic Scenes One D4RT at a Time},
  author={Zhang, Chuhan and Le Moing, Guillaume and Koppula, Skanda and Rocco, Ignacio and Momeni, Liliane and Xie, Junyu and Sun, Shuyang and Sukthankar, Rahul and Barral, Jo{\"e}lle K. and Hadsell, Raia and Ghahramani, Zoubin and Zisserman, Andrew and Zhang, Junlin and Sajjadi, Mehdi S. M.},
  booktitle={CVPR},
  year={2026}
}

@misc{hafner2022masteringataridiscreteworld,
      title={Mastering Atari with Discrete World Models}, 
      author={Danijar Hafner and Timothy Lillicrap and Mohammad Norouzi and Jimmy Ba},
      year={2022},
      eprint={2010.02193},
      archivePrefix={arXiv},
      primaryClass={cs.LG},
      url={https://arxiv.org/abs/2010.02193}, 
}

@misc{qu2025spatialvlaexploringspatialrepresentations,
      title={SpatialVLA: Exploring Spatial Representations for Visual-Language-Action Model}, 
      author={Delin Qu and Haoming Song and Qizhi Chen and Yuanqi Yao and Xinyi Ye and Yan Ding and Zhigang Wang and JiaYuan Gu and Bin Zhao and Dong Wang and Xuelong Li},
      year={2025},
      eprint={2501.15830},
      archivePrefix={arXiv},
      primaryClass={cs.RO},
      url={https://arxiv.org/abs/2501.15830}, 
}

@misc{li2025bridgevlainputoutputalignmentefficient,
      title={BridgeVLA: Input-Output Alignment for Efficient 3D Manipulation Learning with Vision-Language Models}, 
      author={Peiyan Li and Yixiang Chen and Hongtao Wu and Xiao Ma and Xiangnan Wu and Yan Huang and Liang Wang and Tao Kong and Tieniu Tan},
      year={2025},
      eprint={2506.07961},
      archivePrefix={arXiv},
      primaryClass={cs.RO},
      url={https://arxiv.org/abs/2506.07961}, 
}

@misc{hung2025norasmallopensourcedgeneralist,
      title={NORA: A Small Open-Sourced Generalist Vision Language Action Model for Embodied Tasks}, 
      author={Chia-Yu Hung and Qi Sun and Pengfei Hong and Amir Zadeh and Chuan Li and U-Xuan Tan and Navonil Majumder and Soujanya Poria},
      year={2025},
      eprint={2504.19854},
      archivePrefix={arXiv},
      primaryClass={cs.RO},
      url={https://arxiv.org/abs/2504.19854}, 
}

@misc{bu2025univlalearningacttaskcentric,
      title={UniVLA: Learning to Act Anywhere with Task-centric Latent Actions}, 
      author={Qingwen Bu and Yanting Yang and Jisong Cai and Shenyuan Gao and Guanghui Ren and Maoqing Yao and Ping Luo and Hongyang Li},
      year={2025},
      eprint={2505.06111},
      archivePrefix={arXiv},
      primaryClass={cs.RO},
      url={https://arxiv.org/abs/2505.06111}, 
}

@misc{zhang2025dreamvlavisionlanguageactionmodeldreamed,
      title={DreamVLA: A Vision-Language-Action Model Dreamed with Comprehensive World Knowledge}, 
      author={Wenyao Zhang and Hongsi Liu and Zekun Qi and Yunnan Wang and Xinqiang Yu and Jiazhao Zhang and Runpei Dong and Jiawei He and Fan Lu and He Wang and Zhizheng Zhang and Li Yi and Wenjun Zeng and Xin Jin},
      year={2025},
      eprint={2507.04447},
      archivePrefix={arXiv},
      primaryClass={cs.CV},
      url={https://arxiv.org/abs/2507.04447}, 
}

@misc{tan2025interactiveposttrainingvisionlanguageactionmodels,
      title={Interactive Post-Training for Vision-Language-Action Models}, 
      author={Shuhan Tan and Kairan Dou and Yue Zhao and Philipp Krähenbühl},
      year={2025},
      eprint={2505.17016},
      archivePrefix={arXiv},
      primaryClass={cs.LG},
      url={https://arxiv.org/abs/2505.17016}, 
}

@misc{zeng2024adamoetokenadaptiveroutingnull,
      title={AdaMoE: Token-Adaptive Routing with Null Experts for Mixture-of-Experts Language Models}, 
      author={Zihao Zeng and Yibo Miao and Hongcheng Gao and Hao Zhang and Zhijie Deng},
      year={2024},
      eprint={2406.13233},
      archivePrefix={arXiv},
      primaryClass={cs.AI},
      url={https://arxiv.org/abs/2406.13233}, 
}

@misc{wang2025vlaadaptereffectiveparadigmtinyscale,
      title={VLA-Adapter: An Effective Paradigm for Tiny-Scale Vision-Language-Action Model}, 
      author={Yihao Wang and Pengxiang Ding and Lingxiao Li and Can Cui and Zirui Ge and Xinyang Tong and Wenxuan Song and Han Zhao and Wei Zhao and Pengxu Hou and Siteng Huang and Yifan Tang and Wenhui Wang and Ru Zhang and Jianyi Liu and Donglin Wang},
      year={2025},
      eprint={2509.09372},
      archivePrefix={arXiv},
      primaryClass={cs.RO},
      url={https://arxiv.org/abs/2509.09372}, 
}

@misc{li2025spatialforcingimplicitspatial,
      title={Spatial Forcing: Implicit Spatial Representation Alignment for Vision-language-action Model}, 
      author={Fuhao Li and Wenxuan Song and Han Zhao and Jingbo Wang and Pengxiang Ding and Donglin Wang and Long Zeng and Haoang Li},
      year={2025},
      eprint={2510.12276},
      archivePrefix={arXiv},
      primaryClass={cs.RO},
      url={https://arxiv.org/abs/2510.12276}, 
}

@misc{liu2026geometryaware4dvideogeneration,
      title={Geometry-aware 4D Video Generation for Robot Manipulation}, 
      author={Zeyi Liu and Shuang Li and Eric Cousineau and Siyuan Feng and Benjamin Burchfiel and Shuran Song},
      year={2026},
      eprint={2507.01099},
      archivePrefix={arXiv},
      primaryClass={cs.CV},
      url={https://arxiv.org/abs/2507.01099}, 
}

@misc{tian2024predictiveinversedynamicsmodels,
      title={Predictive Inverse Dynamics Models are Scalable Learners for Robotic Manipulation}, 
      author={Yang Tian and Sizhe Yang and Jia Zeng and Ping Wang and Dahua Lin and Hao Dong and Jiangmiao Pang},
      year={2024},
      eprint={2412.15109},
      archivePrefix={arXiv},
      primaryClass={cs.RO},
      url={https://arxiv.org/abs/2412.15109}, 
}

@misc{hu2025videopredictionpolicygeneralist,
      title={Video Prediction Policy: A Generalist Robot Policy with Predictive Visual Representations}, 
      author={Yucheng Hu and Yanjiang Guo and Pengchao Wang and Xiaoyu Chen and Yen-Jen Wang and Jianke Zhang and Koushil Sreenath and Chaochao Lu and Jianyu Chen},
      year={2025},
      eprint={2412.14803},
      archivePrefix={arXiv},
      primaryClass={cs.CV},
      url={https://arxiv.org/abs/2412.14803}, 
}

@misc{wu2023unleashinglargescalevideogenerative,
      title={Unleashing Large-Scale Video Generative Pre-training for Visual Robot Manipulation}, 
      author={Hongtao Wu and Ya Jing and Chilam Cheang and Guangzeng Chen and Jiafeng Xu and Xinghang Li and Minghuan Liu and Hang Li and Tao Kong},
      year={2023},
      eprint={2312.13139},
      archivePrefix={arXiv},
      primaryClass={cs.RO},
      url={https://arxiv.org/abs/2312.13139}, 
}

@misc{xiao2026avavlaimprovingvisionlanguageactionmodels,
      title={AVA-VLA: Improving Vision-Language-Action models with Active Visual Attention}, 
      author={Lei Xiao and Jifeng Li and Juntao Gao and Feiyang Ye and Yan Jin and Jingjing Qian and Jing Zhang and Yong Wu and Xiaoyuan Yu},
      year={2026},
      eprint={2511.18960},
      archivePrefix={arXiv},
      primaryClass={cs.LG},
      url={https://arxiv.org/abs/2511.18960}, 
}

@misc{zheng2025tracevlavisualtraceprompting,
      title={TraceVLA: Visual Trace Prompting Enhances Spatial-Temporal Awareness for Generalist Robotic Policies}, 
      author={Ruijie Zheng and Yongyuan Liang and Shuaiyi Huang and Jianfeng Gao and Hal Daumé III and Andrey Kolobov and Furong Huang and Jianwei Yang},
      year={2025},
      eprint={2412.10345},
      archivePrefix={arXiv},
      primaryClass={cs.RO},
      url={https://arxiv.org/abs/2412.10345}, 
}

@misc{ren2024scubeinstantlargescalescene,
      title={SCube: Instant Large-Scale Scene Reconstruction using VoxSplats}, 
      author={Xuanchi Ren and Yifan Lu and Hanxue Liang and Zhangjie Wu and Huan Ling and Mike Chen and Sanja Fidler and Francis Williams and Jiahui Huang},
      year={2024},
      eprint={2410.20030},
      archivePrefix={arXiv},
      primaryClass={cs.CV},
      url={https://arxiv.org/abs/2410.20030}, 
}

@misc{wu20244dgaussiansplattingrealtime,
      title={4D Gaussian Splatting for Real-Time Dynamic Scene Rendering}, 
      author={Guanjun Wu and Taoran Yi and Jiemin Fang and Lingxi Xie and Xiaopeng Zhang and Wei Wei and Wenyu Liu and Qi Tian and Xinggang Wang},
      year={2024},
      eprint={2310.08528},
      archivePrefix={arXiv},
      primaryClass={cs.CV},
      url={https://arxiv.org/abs/2310.08528}, 
}

@misc{yan2024streetgaussiansmodelingdynamic,
      title={Street Gaussians: Modeling Dynamic Urban Scenes with Gaussian Splatting}, 
      author={Yunzhi Yan and Haotong Lin and Chenxu Zhou and Weijie Wang and Haiyang Sun and Kun Zhan and Xianpeng Lang and Xiaowei Zhou and Sida Peng},
      year={2024},
      eprint={2401.01339},
      archivePrefix={arXiv},
      primaryClass={cs.CV},
      url={https://arxiv.org/abs/2401.01339}, 
}

@misc{wu20153dshapenetsdeeprepresentation,
      title={3D ShapeNets: A Deep Representation for Volumetric Shapes}, 
      author={Zhirong Wu and Shuran Song and Aditya Khosla and Fisher Yu and Linguang Zhang and Xiaoou Tang and Jianxiong Xiao},
      year={2015},
      eprint={1406.5670},
      archivePrefix={arXiv},
      primaryClass={cs.CV},
      url={https://arxiv.org/abs/1406.5670}, 
}

@article{10.1145/37402.37422,
author = {Lorensen, William E. and Cline, Harvey E.},
title = {Marching cubes: A high resolution 3D surface construction algorithm},
year = {1987},
issue_date = {July 1987},
publisher = {Association for Computing Machinery},
address = {New York, NY, USA},
volume = {21},
number = {4},
issn = {0097-8930},
url = {https://doi.org/10.1145/37402.37422},
doi = {10.1145/37402.37422},
journal = {SIGGRAPH Comput. Graph.},
month = aug,
pages = {163–169},
numpages = {7}
}

@misc{hafner2022deephierarchicalplanningpixels,
      title={Deep Hierarchical Planning from Pixels}, 
      author={Danijar Hafner and Kuang-Huei Lee and Ian Fischer and Pieter Abbeel},
      year={2022},
      eprint={2206.04114},
      archivePrefix={arXiv},
      primaryClass={cs.AI},
      url={https://arxiv.org/abs/2206.04114}, 
}

@misc{hansen2024tdmpc2scalablerobustworld,
      title={TD-MPC2: Scalable, Robust World Models for Continuous Control}, 
      author={Nicklas Hansen and Hao Su and Xiaolong Wang},
      year={2024},
      eprint={2310.16828},
      archivePrefix={arXiv},
      primaryClass={cs.LG},
      url={https://arxiv.org/abs/2310.16828}, 
}

@misc{huang2026mimicintentjusttrajectories,
      title={Mimic Intent, Not Just Trajectories}, 
      author={Renming Huang and Chendong Zeng and Wenjing Tang and Jintian Cai and Cewu Lu and Panpan Cai},
      year={2026},
      eprint={2602.08602},
      archivePrefix={arXiv},
      primaryClass={cs.RO},
      url={https://arxiv.org/abs/2602.08602}, 
}

@misc{pertsch2025fastefficientactiontokenization,
      title={FAST: Efficient Action Tokenization for Vision-Language-Action Models}, 
      author={Karl Pertsch and Kyle Stachowicz and Brian Ichter and Danny Driess and Suraj Nair and Quan Vuong and Oier Mees and Chelsea Finn and Sergey Levine},
      year={2025},
      eprint={2501.09747},
      archivePrefix={arXiv},
      primaryClass={cs.RO},
      url={https://arxiv.org/abs/2501.09747}, 
}

@misc{zhou2026roboreferspatialreferringreasoning,
      title={RoboRefer: Towards Spatial Referring with Reasoning in Vision-Language Models for Robotics}, 
      author={Enshen Zhou and Jingkun An and Cheng Chi and Yi Han and Shanyu Rong and Chi Zhang and Pengwei Wang and Zhongyuan Wang and Tiejun Huang and Lu Sheng and Shanghang Zhang},
      year={2026},
      eprint={2506.04308},
      archivePrefix={arXiv},
      primaryClass={cs.RO},
      url={https://arxiv.org/abs/2506.04308}, 
}


\end{document}